\documentclass[letterpaper, 10 pt, conference]{ieeeconf}  
\IEEEoverridecommandlockouts                              

\usepackage{cite}
\usepackage{amsmath,amssymb,amsfonts}
\usepackage{graphicx}
\usepackage{textcomp}
\usepackage{xcolor}
\usepackage{todonotes}
\usepackage{amsmath}
\usepackage{leftidx}
\usepackage{siunitx}
\usepackage{multirow}
\usepackage{footnote}
\usepackage[utf8]{inputenc}
\usepackage{array}
\usepackage{mdwmath}
\usepackage{mdwtab}
\usepackage{eqparbox}
\usepackage{url}
\usepackage{cite}
\usepackage{amsmath,amssymb,amsfonts}
\usepackage{algorithm2e}
\RestyleAlgo{ruled}
\usepackage{textcomp}
\usepackage{lettrine}
\usepackage{caption}
\usepackage{subcaption}
\usepackage[export]{adjustbox}
\usepackage{amsmath}
\usepackage{leftidx}
\usepackage{siunitx}
\usepackage{multirow}
\usepackage{balance}
\usepackage[export]{adjustbox}
\usepackage{booktabs}
\usepackage{hyperref}
\usepackage{balance}

\usepackage{makecell}
\usepackage{censor}

\title{\LARGE \bf
Metrically Biased, Visually Consistent: The Error Structure of Depth-Lifted Dynamic Points in Monocular-Inertial SLAM
}

\author{Marco Giberna, Miguel Fernandez-Cortizas, Jose Luis Sanchez-Lopez, and Holger Voos
\thanks{Authors are with the Automation and Robotics Research Group, Interdisciplinary Centre for Security, Reliability and Trust (SnT), University of Luxembourg. Holger Voos is also associated with the Faculty of Science, Technology and Medicine, University of Luxembourg, Luxembourg.
\tt{\small{\{marco.giberna, miguel.fernandez, joseluis.sanchezlopez, holger.voos\}}@uni.lu}}%
}

\begin{document}

\maketitle
\thispagestyle{empty}
\pagestyle{empty}


\begin{abstract} \label{abstract}
Monocular-inertial SLAM cannot triangulate independently moving points without additional motion or metric constraints, so dynamic points lifted into 3D must obtain their depth from another source.
We study the error introduced when learned metric monocular depth is used for this purpose.
Across six dynamic-SLAM sequences, pedestrian points achieve 0.7-2.2px median reprojection residual while remaining 0.31-0.80 m from ground-truth.
We show that the two-keyframe shared translation model carries a one-parameter gauge family for exact shared-translation solutions: scaling endpoint depths changes the metric configuration, including the shared translation, while preserving all image bearings.
Across two metric-depth models, direct error decomposition shows an evident error component shared by points on the same pedestrian at each keyframe. Shuffled-correspondence controls reveal additional temporal dependence in the remaining point-specific error. 
Consequently, spatial averaging provides little suppression, whereas short-interval differencing cancels a substantial part of the error, including for the full 3D displacement.
Finally, a controlled GT-reference experiment shows that calibrating depth against the static SLAM map transfers metric error from that reference into pedestrian depth.
These results distinguish image consistency from metric accuracy and show how the representation and metric reference used by a dynamic-object frontend determine the propagation of monocular-depth error.
\end{abstract}
\section{Introduction}\label{sec:introduction}
A robot that shares space with people needs to know where those people are, in meters.
Almost everything it then does depends on that number being accurate.
Planning a path around someone requires a metric clearance, deciding whether to brake requires comparing a distance against a stopping distance, predicting where a person will be in two seconds requires knowing where they are now and how fast they are actually moving, not how fast they appear to move in the image \cite{rudenko2020human}.
A position error of a meter is not a degraded estimate of the same situation, it is a different situation, one in which a safe passing distance becomes a near miss.

\begin{figure}[t]
\centering
\includegraphics[width=\columnwidth]{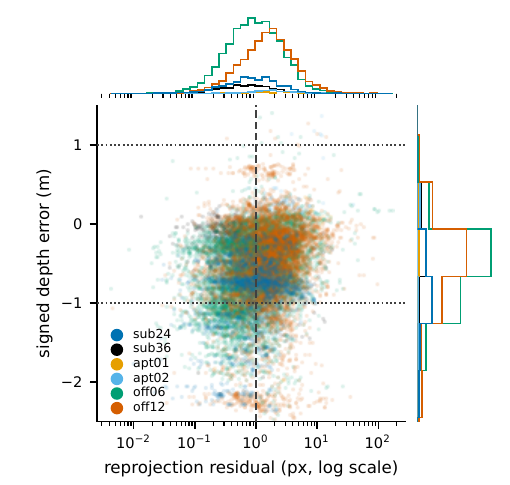}
\caption{\textbf{Image-space agreement does not imply metric accuracy.} 
Each marker is a tracked pedestrian point from the shared-translation evaluation. The horizontal axis is its end-keyframe reprojection residual in pixels, the vertical axis is its signed optical-depth error in meters. Dashed lines mark one pixel and $\pm 1$ m. Colors denote sequences, marginal histograms are shown at top and right.}
\label{fig:gap}
\end{figure}

For much of the last decade, dynamic SLAM has approached moving people primarily as something to be removed.
Detect them, mask them, and protect the ego-motion estimate against them \cite{bescos2018dynaslam} \cite{ballester2021dot}.
That problem is now largely explored, and attention has moved to the more challenging but useful one: representing moving objects as first-class entities in the map, with their own positions and motions \cite{zhang2020vdoslam} \cite{bescos2021dynaslam} \cite{Huang_2020_CVPR}.
This is the capability a robot actually needs, and it brings the metric question to the front.

It also exposes an asymmetry that is fundamental rather than incidental.
A SLAM system recovers static structure for free, because a fixed point observed from two known camera poses is determined by the intersection of two rays\cite{ORBSLAM3_TRO}. 
A moving point is not: between the last two observations it has undergone a motion, so triangulation fails, and the problem has more unknowns than the images provide constraints.
This is a long-standing result, a moving point is recoverable from a monocular sequence only under assumptions on its trajectories \cite{avidan2000trajectory} \cite{kaminski2002trajectory}, and the relative scale between independently moving bodies is unobservable without additional information \cite{ozden2010multibody}.
Depth for a moving point cannot be recovered by the machinery that recovers everything else. It has to come from outside the geometry.

Systems that estimate object motion are almost uniformly stereo or RGB-D \cite{zhang2020vdoslam} \cite{bescos2021dynaslam} \cite{Huang_2020_CVPR} \cite{qiu2022airdos}, and a depth sensor solves the problem.
But many of the platforms that most need to reason about people cannot rely on them. 
For these, the minimal configuration capable of metric mapping is monocular-inertial \cite{delmerico2018benchmark}, and for these, the depth of a moving point remains unsolved.

Learned monocular depth estimation appears to close exactly this gap.
Recent models predict metric depth from a single image, densely, at a quality and computational cost that would have seemed implausible a few years ago\cite{depthanything3} \cite{yin2023metric}.
The construction that follows is immediate and is becoming common: take the predicted depth at the pixel of a tracked point on a moving person, lift it to 3D with the SLAM camera pose, and treat the result as a measurement. One must not forget though that this is an estimate, and must be treated as one.

This paper asks what that estimated measurement is actually worth, and finds that the usual ways of checking cannot tell.
Systems of this kind report camera-trajectory accuracy and overlap-based detection or tracking scores\cite{zhang2022motslammotassistedmonoculardynamic}.
Neither reveals whether an object's 3D position is metrically correct, and there is reason to expect that it is not: in monocular 3D detection, error along the depth axis dominates all other error sources \cite{ma2021delving}, at the point that metrics have been redesigned to tolerate it \cite{hung2024let3daplongitudinalerrortolerant}.
A classic SLAM diagnostic, reprojection residual, is insufficient for this purpose.
In our evaluation, low image-space residuals coexist with large metric depth error (Fig.~\ref{fig:gap}). 
Section \ref{sec:reprojection_metric_gap} shows why this is geometrically possible under the two-keyframe shared-translation model. The image bearings admit a one-parameter family of metrically different exact solutions. The magnitude and sign of the observed error are then determined by the external depth prior and, when used, its map-based calibration.

We measure this across the sequences of a dynamic SLAM benchmark that contain moving people\cite{Rosinol21Kimera}, with the findings checked on two real datasets. 
Under the two-keyframe shared-translation model studied here, bearings-only refinement cannot select a unique metric configuration. 
The selected solution therefore depends on the learned depth prior and, when that prior is corrected against the static reconstruction, on the metric reference supplied by the SLAM map.
The contributions of this work are:
\begin{itemize}
    \item A paired image-space and metric characterization of depth-lifted dynamic points, together with a one-parameter family of exact shared-translation solutions showing why bearings do not determine metric scale.
    \item A cross-model decomposition of pedestrian depth error into a sequence-wide bias, error shared by the pedestrian at each keyframe, and point-specific residual error, together with shuffled-correspondence controls showing that temporal dependence remains after the shared component is removed. This structure explains why spatial averaging is ineffective while short-term displacement errors cancel substantially. 
    \item A controlled reference-replacement experiment showing that map-based depth calibration transfers metric error from the static reconstruction into dynamic-object depth, replacing only the static reference by ground-truth depth reduces pedestrian median absolute error by 10-61\% on the evaluated sequences.
\end{itemize}


\section{Related Work}\label{sec:related_work}
\subsection{Object Motion Estimation in Dynamic SLAM}
Dynamic SLAM systems either reject moving objects to protect the ego-motion estimator or explicitly estimate their motion.
Systems in the latter class predominantly rely on stereo or RGB-D sensing: VDO-SLAM\cite{zhang2020vdoslam}, DynaSLAM II\cite{bescos2021dynaslam}, ClusterVO\cite{Huang_2020_CVPR}, TwistSLAM\cite{gonzalez2022twistslam}, TwistSLAM++\cite{gonzalez2023twistslamplusplus}, AirDOS\cite{qiu2022airdos} obtain metric dynamic structure from additional depth information.
MOTSLAM\cite{zhang2022motslammotassistedmonoculardynamic} is a monocular exception, lifting foreground features to 3D with learned single-view depth before jointly optimizing camera, object and map states.
Our focus differs from these works. 
Rather than evaluating ego-motion or object tracking, we ask whether the resulting depth-lifted dynamic points are themselves metrically accurate. 
This is particularly relevant for pedestrians, whose non-rigid motion limits the applicability of rigid-object priors commonly used, for instance, for vehicles.

\subsection{Metric Scale for Moving Object from Monocular Sensing}
The underlying geometric ambiguity is well established. 
Avidan and Shashua\cite{avidan2000trajectory} and Kaminski and Teicher\cite{kaminski2002trajectory} show that moving points can be recovered from monocular sequences only under assumptions on their trajectories, while Ozden et al.\cite{ozden2010multibody} show that the relative scale between independently moving bodies is otherwise unobservable.
Nair et al.\cite{nair2020swapnil} report meter-scale trajectory errors for monocular multibody SLAM, illustrating the practical consequence of this ambiguity.
Qiu et al. \cite{qiu2018estimating} recover metric dynamic-object poses from monocular-inertial sensing by coupling object scale to the ego trajectory and derive the corresponding observability conditions and degeneracies.
We study a different construction: metric depth is supplied by a learned monocular prior and subsequently referenced to static SLAM map points. 
Sec. \ref{sec:reprojection_metric_gap} analyzes the remaining gauge in the resulting two-keyframe formulation, while Sec. \ref{sec:scale_transfer} tests how error in the static reference propagates through this calibration.

\subsection{Error Structure of Learned Monocular Depth}
Metric monocular-depth models supply dense single-image depth suitable for lifting image features into 3D\cite{depthanything3} \cite{yin2023metric}.
However, their errors are structured rather than independent per-pixel noise.
Prior analyses report global scale compression and image-dependent affine distortion \cite{kubota2025biases}, while video-depth methods explicitly enforce temporal consistency in scale and shift to avoid frame-to-frame drift \cite{han2026ptcdepthposerefinedmonoculardepth} \cite{Chen_2025_CVPR}.
This structure matters for estimator design.
Independent errors would decrease under spatial averaging as $1/\sqrt{N}$, whereas differencing two independent observations would increase their RMS magnitude by approximately $\sqrt{2}$.
Section \ref{sec:affine_error} measures opposite behavior across two metric-depth models: errors are strongly correlated across points on the same pedestrian and across nearby observations of the same point.

\subsection{Longitudinal Error in Monocular 3D Localization}
Related work in monocular 3D detection  identifies depth-axis localization as dominant error source \cite{ma2021delving}. 
LET-3D-AP \cite{hung2024let3daplongitudinalerrortolerant} goes further by explicitly tolerating longitudinal localization error when evaluating camera-only 3D detection. 
These results concern single-frame rigid-object detection, they do not establish whether temporal tracking inside a SLAM backend removes the metric ambiguity. 
We show that, for the two-keyframe shared-translation model studied here, low image-space residual remains compatible with considerable metric depth error.


\section{System and Evaluation Setup}\label{sec:methodology}
\subsection{Dynamic Point Observations}\label{sec:methodology_observation}
The system under study is monocular-inertial ORB-SLAM3\cite{ORBSLAM3_TRO}. 
Alongside the standard static map, it maintains observations of points on moving pedestrians. 
YOLO26\cite{jocher2026ultralyticsyolo26unifiedrealtime} provides pedestrian masks, while Shi–Tomasi features tracked by pyramidal Lucas–Kanade optical flow maintain point identities across frames. Pedestrian instances are associated from the tracked-point overlap of consecutive masks.
At each keyframe, every tracked pedestrian point is lifted to 3D using the monocular depth estimate at its pixel and the SLAM camera pose.

Estimation operates over intervals. An interval is a pair of consecutive keyframes on the same pedestrian track, with points associated between its endpoints by persistent identity rather than by re-matching.
Intervals span 0.15-0.30s at the system's keyframe rate.
Evaluation intervals require at least four associated points and valid endpoint observations. 
Additional experiment-specific filtering is stated with the corresponding analysis. 

\subsection{Monocular Depth and Scale Correction}\label{sec:methodology_monocular_depth}
Depth is estimated with Depth Anything 3 Metric-Large (DA3) \cite{depthanything3}. 
The input image is isotropically resized with aspect ratio preserved and padded to the network resolution.
DA3 predicts canonical optical-axis depth $d_c$ for a resized focal length $f_c = 300px$, following the model's metric conversion, we recover camera-Z depth as $z = d_c \cdot f / f_c$ where $f$ is the focal length after image resizing.
The resulting metric depth map is cropped from the padded network output and resized back to the original image resolution before pedestrian tracks are sampled.


In fact, this pipeline's depth is not the network's raw uncorrected output.
A validation stage fits a scalar affine correction in inverse-depth space, 

\begin{equation}\label{eq:scalar_affine_correction_inverse_depth}
    \frac{1}{z_{corr}} = a \cdot \frac{1}{z_{unc}} + b
\end{equation}

once per keyframe, by RANSAC followed by weighted least squares over correspondences between the depth map and the depths of static ORB-SLAM3 map points reprojected into that keyframe.
Fits whose parameters fall outside plausibility bounds are rejected and the previous state carried forward.
Accepted parameters are smoothed across keyframes by an exponential moving average with $\alpha = 0.2$, and the smoothed parameters are applied uniformly to every pixel of the keyframe's depth map.

Two properties of Eq. \ref{eq:scalar_affine_correction_inverse_depth} matter for what follows. 
First, the correction is fitted only against static map points, not against any ground truth or points on the tracked pedestrians, so measurements of pedestrian depth bias computed from corrected depth are not circular.
Second, Eq. \ref{eq:scalar_affine_correction_inverse_depth} is a single global scalar pair per keyframe, applied identically to every pixel, therefore it cannot represent any spatially varying component of the depth error.

Sections \ref{sec:affine_error_spatial_common_mode} and \ref{sec:affine_error_temporal_correlation_3D_error} separately verify that the reported spatial and temporal error structure is already present in uncorrected depth before this correction or its temporal smoothing.


\subsection{Shared-Translation Model}\label{sec:methodology_translation_model}
Several results concern a model in which all points on one pedestrian share a single translation across an interval.
In the same ray-depth parametrization, assigning every point its own translation requires $5n$ variables: two endpoint depth and one 3D translation per point. 
Sharing the translation reduces this to $2n +3$.

For $n$ points observed at keyframes with rotation $R_0, R_1$, camera centers $c_0,c_1$, and calibrated z-normalized bearings $r_0^i, r_1^i$, we write

\begin{equation}\label{eq:parameter_vector}
    x = [ d, \lambda_0^1 \cdots \lambda_0^n, \lambda_1^1 \cdots \lambda_1^n] \in R^{2n+3}
\end{equation}

with $\lambda_j^i$ being the optical-axis depth of point $i$ at endpoint $j$, world points $p_j^i =  R_j \lambda_j^i r_j^i +c_j$, and shared-motion residual 

\begin{equation}\label{eq:per_point_residual}
    \rho_i(x) = p_1^i - p_0^i - d
\end{equation}

Eq. \ref{eq:per_point_residual} is the Euclidean consistency residual used in the refinement experiment, it is not an image reprojection residual.
The bearings determine point direction but not distance along the ray.
Section \ref{sec:reprojection_metric_gap} distinguishes the exact-solution ambiguity of this model from the behavior of the Euclidean objective when the shared-translation assumption is not satisfied exactly.

A pedestrian does not satisfy this model exactly because articulated body parts have different motions. 
We use the shared translation as an entity-level approximation, the gauge result of Sec. \ref{sec:reprojection_metric_gap_refinement} concerns the exact model, while Sec. \ref{sec:reprojection_metric_gap_scale_collapse} treats the nonzero residual arising under model mismatch.

For the reprojection evaluation, points in each two-keyframe interval are split into fit and held-out subsets by persistent identity.
A shared-translation is estimated from the depth-lifted fit points, and each held-out point is then propagated from its first-frame depth-lifted position and reprojected into the second image.
The reported residual is the Euclidean pixel distance to its observed tracked location.
Ground-truth camera poses are used to isolate dynamic-point and motion error from ego-pose error. Ground-truth point depth is used only for metric evaluation.






\subsection{Evaluation Protocol}\label{sec:methodology_eval_protocol}
Evaluation uses the uHumans2 benchmark\cite{Rosinol21Kimera} which provides exact ground-truth depth and camera trajectories.
We use six sequences containing pedestrians, tuning and freezing thresholds and parameters against the sub-36 sequence. 
Because point errors observed on the same pedestrian are not independent, uncertainty is estimated by resampling all points from a pedestrian observation together, and by resampling complete intervals for temporal statistics.
Cross-model evaluation additionally uses Metric3Dv2 ViT-Small \cite{yin2023metric} with its native metric inference.
Section \ref{sec:affine_error_real} additionally validates the results on two real datasets, EMDB \cite{kaufmann2023emdb}, which supplies a posed body mesh from motion-capture ground-truth, and the Bonn RGB-D Dynamic dataset \cite{palazzolo2019iros}, which supplies sensor depth.

\section{Reprojection-Metric Gap}\label{sec:reprojection_metric_gap}

\begin{figure}[!ht]
\centering
\includegraphics[width=0.7\columnwidth]{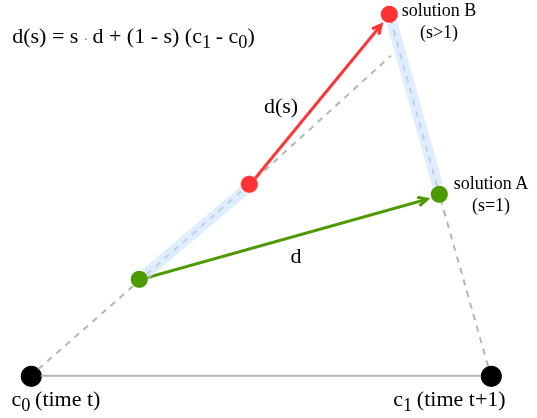}
\caption{\textbf{One-parameter gauge family for an exact shared-translation solution.} Scaling endpoint depths changes the point ranges and shared translation while preserving the observed bearings and zero shared-motion residual. 
}
\label{fig:gauge}
\end{figure}

\subsection{The Gap}\label{sec:reprojection_metric_gap_gap}
Table \ref{tab:image_metric_accuracy} reports complementary image-space and metric measurements of the depth-lifted pedestrian estimates. 
Reprojection is evaluated on held-out points from the shared-translation experiment, whereas the 3D statistics use all valid depth-lifted pedestrian observations, their sample counts therefore differ. 

The two metrics show different behavior across sequences.
For example, sub-24 has one of the lowest median reprojection errors, 0.890 px on the reprojection-evaluation points, while its  median 3D position error over all valid depth-lifted observations is the largest, 0.802 m. On the other hand, apt-02 has the lowest median 3D error, 0.325 m, despite one of the larger reprojection errors.
\begin{table}[t]
    \vspace{5pt}
    \centering
    \setlength{\tabcolsep}{2pt}
    \caption{\textbf{Image-space and metric error of depth-lifted pedestrian points.} Reprojection uses held-out points, 3D statistics use all valid observations, hence the different $N$. Medians are point-weighted except the median of per-interval medians. Values are in pixels and meters respectively.}
    \label{tab:image_metric_accuracy}
    \begin{tabular}{@{}lrrrrrrrrr@{}}
    \toprule
    & \multicolumn{4}{c}{Reprojection (px)} & \multicolumn{4}{c}{3D position (m)} & \\
    \cmidrule(lr){2-5}\cmidrule(lr){6-9}
    Sequence & $N$ & median & p95 & \makecell{ interval \\ median} & $N$ & median & p95 & \makecell{signed \\ $z$ bias} \\
    \midrule
    sub-24 & 1583 & 0.890 & 4.202 & 1.068 & 7556  & 0.802 & 2.205 & $-0.765$ \\
    sub-36 & 853   & 0.740 & 4.466 & 1.273 & 3888  & 0.305 & 1.414 & $-0.272$ \\
    apt-01 & 156   & 2.225 & 9.060 & 2.539 & 837     & 0.436 & 3.159 & $-0.332$ \\
    apt-02 & 245   & 1.778 & 7.490 & 1.738 & 1341  & 0.325 & 2.205 & $+0.057$ \\
    off-06 & 7897 & 0.931 & 4.714 & 1.428 & 33704 & 0.544 & 1.588 & $-0.521$ \\
    off-12 & 5782 & 1.563 & 7.183 & 1.834 & 27328 & 0.549 & 2.780 & $-0.468$ \\
    \bottomrule
    \end{tabular}
\end{table}
Fig.~\ref{fig:gap} shows the same data per point. 
The horizontal spread is narrow and the vertical spread is not, so the estimator is image-consistent while metrically inaccurate. 
And the cloud has no diagonal structure: within a sequence, a point with a smaller reprojection residual is not a point with a smaller metric error. 
A matched-population reanalysis gives the same reprojection-metric gap, while direct correlation analysis shows only a weak association between reprojection residual and metric error (Spearman $|\rho|\leq 0.15$), varying the interval-quality threshold also leaves this conclusion unchanged.

The signed depth-axis bias is the informative component.
It is negative  in five out of six sequences and comparable in magnitude to the total 3D error, meaning the error is systematic displacement along the viewing ray. 
Points are estimated closer to the camera than they are.

\subsection{Exact-Solution Gauge Freedom}\label{sec:reprojection_metric_gap_refinement}
Consider a configuration satisfying the shared-translation model exactly, $\rho_i = 0$ for all $i$.
For any $s>0$, scale every endpoint depth as $\lambda_j^i(s)=s\lambda_j^i$. The corresponding world point is $p_j^i(s)=c_j+s(p_j^i-c_j)$, hence the shared translation is 
\begin{equation}\label{eq:shared_translation}
    d(s) = sd + (1-s) (c_1-c_0)
\end{equation}
The additional term is independent of point index, so every point remains consistent with the same translation.
Moreover, $\rho_i(s)=s \rho_i=0$. Thus the exact model admits a one-parameter family of metrically different solutions with identical image bearings.
Eq. \ref{eq:shared_translation} also shows that the shared translation changes along the family: neither endpoint position nor metric translation is uniquely determined by the two-view bearings.

Positive depth alone restricts the family to $s>0$ but does not select a unique value.
Likewise, constraints invariant to uniform scale cannot remove the ambiguity, an additional absolute metric constraint on the dynamic state is required.

\subsection{Noisy Euclidean Refinement Has a Scale-Collapse Direction}\label{sec:reprojection_metric_gap_scale_collapse}
The exact gauge above describes the zero-residual model.
Real pedestrian tracks, however, do not satisfy one rigid shared translation exactly because of articulation, tracking error, and measurement noise.
In this case the Euclidean residual (Eq. \ref{eq:per_point_residual}) behaves differently under the same transformation, $\rho_i(s)=s \rho_i$. Consequently, $\sum_i||\rho_i(s)||_2^2=s^2 \sum_i||\rho_i||_2^2$. 
The implemented refinement applies a monotone soft-$L_1$ loss to the Cartesian residual components, so the same contraction decreases its cost whenever any residual is nonzero. 
The exact gauge direction therefore becomes a scale-collapse direction under model mismatch.

The implemented 0.05-100 m depth bounds truncate but do not resolve this collapse: 78.5 \% of returned solutions still admit a bound-feasible contraction with lower cost, and 20.0\% reach the lower bound. 
A rigid synthetic control retains zero residual along the gauge family, while perturbation produces the predicted linear scaling.

The degradation of noisy shared translation refinement should therefore not be interpreted as empirical evidence of the gauge alone.
Non-rigid model mismatch creates the non-zero residual, after which the Euclidean objective favors contraction along the same scale direction.

\subsection{What Selects Metric Scale}\label{sec:reprojection_metric_gap_scale_selection}
The family above contains a free metric scale that the image bearings do not determine.
Before Euclidean refinement, the depth prior supplies the metric location of each dynamic point along its viewing ray. A uniform multiplicative depth error applied to both endpoints, $\lambda_{est}=\alpha \lambda_{true}$, moves the state along this family with $s=\alpha$. 

For exact shared motion, image measurement cannot distinguish members of this family.
For noisy or non-rigid observations, the Euclidean consistency objective does not recover the missing scale either, instead, Sec. \ref{sec:reprojection_metric_gap_scale_collapse} shows that it favors contraction until constrained numerically. 
Metric accuracy must therefore come from information outside this bearings-only shared-translation formulation.



The reprojection-metric gap of Table \ref{tab:image_metric_accuracy} is therefore consistent with an image-space-consistent solution whose metric configuration is not uniquely selected by the two-view bearings.
Section \ref{sec:affine_error} examines how errors in that prior propagate into absolute positions and short-term motion.

\section{Correlated Depth Error Structure and the Averaging/Differencing Asymmetry}\label{sec:affine_error}
The metric configuration is selected by the depth prior, so its error structure determines how error propagates into both absolute positions and inter-frame quantities.
The depth errors contain systematic bias, so comparison with the $1/\sqrt{N}$ and $\sqrt{2}$ zero-mean independent-noise reference alone cannot establish correlation.
We therefore decompose each point error $b_{g,i}$ into a sequence-wide bias $\mu_{seq}$, a component shared by the pedestrian at that keyframe $u_g$ and a point-specific residual $\epsilon_{g,i}$, so that $b_{g,i}=\mu_{seq} + u_g + \epsilon_{g,i}$.
We then test temporal dependence against a shuffled-correspondence control. 

The resulting structure is consistent across both tested depth models.
After removing the sequence-wide mean, a large fraction of the remaining error is shared by points belonging to the same pedestrian at the same keyframe. 
This shared component is itself persistent across nearby observations. 
Point-specific residuals also retain temporal dependence after the shared component is removed, showing that short-term cancellation is not explained by shared bias alone.

\subsection{Low-Dimensional Structure in Depth Bias}\label{sec:affine_error_bias}
For each pedestrian/keyframe we fit $z_{est} = \alpha z_{gt} + \beta$.
For DA3, this affine model explains approximately 90-100\% of the depth error variation, 
although $\alpha$ and $\beta$ are strongly coupled over the narrow pedestrian depth range, and Metric3D gives weaker affine fits on  several sequences.
We therefore use it only as evidence of structured error, the cross-model result is given by the direct decomposition below.

\begin{table}[t]
    \vspace{5pt}
    \centering
    \caption{\textbf{Depth-error decomposition.} $f_{shared}$ is the fraction of global mean-bias-corrected depth MSE attributable to the shared pedestrian-level error component,  $\rho_u$ is its temporal correlation. $R_{temp,res}$ and $R_{3D,res}$ are residual temporal and 3D differencing ratios after removing the shared component. Shuf. denotes shuffled-correspondence medians.}
    \label{tab:asymmetry}
    \setlength{\tabcolsep}{4pt}
    \begin{tabular}{@{}llcccc@{}}
        \toprule
        Sequence & Model &
        $f_{shared}$ &
        $\rho_{u}$ &
        \makecell{$R_{temp,res}$ \\ true/shuf.} &
        \makecell{$R_{3D,res}$ \\ true/shuf.} \\
        \midrule
        sub-24 & DA3      & 0.490 & 0.922 & 0.885 / 1.422 & 0.861 / 1.422 \\
               & Metric3D & 0.809 & 0.959 & 0.884 / 1.421 & 0.855 / 1.420 \\
        sub-36 & DA3      & 0.461 & 0.870 & 1.022 / 1.418 & 0.949 / 1.418 \\
               & Metric3D & 0.658 & 0.800 & 0.912 / 1.418 & 0.830 / 1.418 \\
        off-06 & DA3      & 0.603 & 0.967 & 0.989 / 1.416 & 0.987 / 1.416 \\
               & Metric3D & 0.456 & 0.837 & 0.966 / 1.414 & 0.964 / 1.414 \\
        off-12 & DA3      & 0.908 & 0.955 & 0.841 / 1.418 & 0.804 / 1.419 \\
               & Metric3D & 0.808 & 0.869 & 0.820 / 1.415 & 0.808 / 1.415 \\
        \bottomrule
    \end{tabular}
\end{table}

\subsection{Shared Pedestrian-Level Error}\label{sec:affine_error_spatial_common_mode}
For depth error $b_{g,i} = z^{est}_{g,i}-z^{gt}_{g,i}$ of point $i$ in the pedestrian-level set $g$, we first remove the sequence-wide mean $\mu_{seq}$ and write $u_g+\epsilon_{g,i}$, where $u_g$ is the mean residual error of that pedestrian-level set and $\epsilon_{g,i}$ is the remaining point-specific component.
Point-weighted, the corresponding MSE decomposes as $\mathbb{E}[u_g^2]+\mathbb{E}[\epsilon^2]$. Across the two depth models, the fraction $f_{shared}=\frac{\mathbb{E}[u_g^2]}{\mathbb{E}[(b-\mu_{seq})^2]}$ ranges from 0.46 to 0.91 on the well-populated synthetic sequences. 
Therefore, a considerable part of the error remaining after removal of global bias is shared across points on the same pedestrian at the same instant.

To check whether the shared error is explained only by a simple scale-and-offset distortion, we first remove the affine depth trend estimated from the other keyframes.
The shared fraction still remains 0.48-0.91 on the four well-populated sequences.
Thus, the affine model captures only part of the structure, a substantial error component is still shared across points on the same pedestrian.

\subsection{Temporal Correlation and 3D Error Cancellation}\label{sec:affine_error_temporal_correlation_3D_error}
The common pedestrian-level error also persists over time. 
On the four well-populated sequences, the Pearson correlation between the shared components at the two interval endpoints is 0.80-0.97 across the two depth models.

To determine whether temporal cancellation is explained only by this shared component, we remove the mean error independently at each pedestrian/interval endpoint and compare the residual errors of identical tracked points.
The resulting point-specific residual remains correlated: Pearson correlations are approximately 0.51-0.67 on the four large sequences.
We quantify this cancellation by the RMS differencing ratio
\begin{equation}\label{eq:rtemp_res}
    R_{temp,res} = \frac{\sqrt{\mathbb{E}_i\left[ (\epsilon_1^i-\epsilon_0^i)^2 \right]}}{\sqrt{\mathbb{E}_{i,j}\left[ (\epsilon_j^i)^2 \right]}}
\end{equation}
where the denominator pools residual errors from both interval endpoints. Independent zero-mean endpoint errors of equal variance would give $R_{temp,res}=\sqrt{2}$.

To test whether this residual cancellation depends on correspondence to the same physical point, endpoint-1 point identities are shuffled within each pedestrian interval.
This preserves each endpoint's error distribution, sample count, and pedestrian-level component while destroying only the same-point correspondence. 
The true residual ratios are 0.82-1.02, compared with shuffled medians near $\sqrt{2}$, none of the 1000 shuffled trials in the reported sequence/model pairs exhibits as much cancellation as the true correspondence.

For the full 3D analysis, define the endpoint position and displacement error as 
\begin{equation}\label{eq:disp_error}
    e_{p,j} = \hat{p}_j^i - p_j^{i,gt}, \ \ e_{\Delta}^i = e_{p,1}^i-e_{p,0}^{i}
\end{equation}
and
\begin{equation}\label{eq:r3d}
    R_{3D}=\frac{\sqrt{\mathbb{E}_i \left[||e_{\Delta}^i||_2^2\right]}}{\sqrt{\mathbb{E}_{i,j}\left[ ||e_{p,j}^i||_2^2 \right]}}
\end{equation}
For the residual analysis in Table \ref{tab:asymmetry}, let $\bar{e}_{p,g,j}$ denote the mean position-error vector of pedestrian $g$ at endpoint $j$, and define $\tilde{e}_{p,j}^i={e}_{p,j}^i-\bar{e}_{p,g,j}$. The corresponding ratio is
\begin{equation}\label{eq:r3d_res}
    R_{3D,res}=\frac{\sqrt{\mathbb{E}_i \left[ ||\tilde{e}_{p,1}^i-\tilde{e}_{p,0}^i||_2^2\right]}}{\sqrt{\mathbb{E}_{i,j} \left[||\tilde{e}_{p,j}^i||_2^2 \right]}}
\end{equation}
Ground-truth camera poses are used to express endpoint errors in the common world frame and isolate depth-error propagation from ego-pose error.
The resulting $R_{3D,res}$ values are 0.80-0.99, compared with shuffled-correspondence medians of approximately 1.41.

Short-term displacement therefore benefits from two effects: an error component shared by the pedestrian that persists between nearby observations, and a weaker but measurable temporal dependence of the remaining point-specific error.
The shuffled-correspondence control shows that the latter cannot be explained by nonzero bias alone.

We next test whether either structure is introduced by the map calibration or its temporal smoothing.

We ablate the correction pipeline using uncorrected DA3, map calibration without temporal smoothing, and calibration with EMA.
The uncorrected metric prediction already exhibits the averaging/differencing asymmetry, with spatial ratios of 0.97-1.77, temporal ratios of 0.18-0.48, and $R_{3D}$ of 0.18-0.47.
Calibration and EMA modify these magnitudes but do not create the phenomenon.


\subsection{Real-Image Evaluation}\label{sec:affine_error_real}
The previous subsections measured on rendered imagery with exact ground truth. 
Learned depth priors derive from natural image statistics, so whether the error structure reproduces on real images is a separate question.

\textbf{EMDB} \cite{kaufmann2023emdb} provides ground-truth SMPL body meshes, and two properties make it a stronger test.
The depth reference is a posed mesh rather than a depth sensor, so it carries no sensor noise floor.
Correspondence is by SMPL vertex index, so differencing compares the same physical point rather than an optical-flow match. We require each vertex to be the frontmost surface at its pixel in both frames.
\begin{table}[]
    \vspace{5pt}
    \centering
    \caption{\textbf{Real-image evaluation on EMDB and Bonn.}
    Spatial ratio compares averaged with individual RMS error, indep. is $1/\sqrt{N}$. Temporal corr. and cancel. measure correspondence-level persistence and differencing.}
    \label{tab:real_data_emdb}
    \setlength{\tabcolsep}{4pt}
    \begin{tabular}{@{}l@{}rrrrrr@{}}
    \toprule
    & Depth & & \multicolumn{2}{c}{Spatial} & \multicolumn{2}{c}{Temporal}\\
    \cmidrule(lr){4-5}\cmidrule(lr){6-7}
    Sequence & (m) & affine & ratio & indep. & corr. & cancel. \\
    \midrule
    \multicolumn{7}{@{}l}{\emph{EMDB} (mesh reference, vertex correspondence)} \\
    P9-78  & 2.14 & 0.997 & 1.046 & 0.0025 & 0.859 & 0.152 \\
    P9-80  & 1.97 & 0.992 & 0.999 & 0.0025 & 0.687 & 0.196 \\
    P4-36  & 2.30 & 0.739 & 0.846 & 0.0026 & 0.758 & 0.468 \\
    P2-24  & 1.92 & 0.741 & 0.818 & 0.0020 & 0.798 & 0.480 \\
    P3-28  & 2.20 & 0.927 & 0.962 & 0.0022 & 0.919 & 0.259 \\
    \midrule
    \multicolumn{7}{@{}l}{\emph{Bonn} (sensor reference, flow correspondence)} \\
    sync   & 1.25 & 0.105 & 0.399 & 0.0034 & 0.565 & 0.902 \\
    sync2  & 1.46 & 0.678 & 0.799 & 0.0045 & 0.308 & 0.715 \\
    crowd2 & 1.28 & 0.427 & 0.519 & 0.0034 & 0.557 & 1.050 \\
    crowd3 & 1.89 & 0.248 & 0.430 & 0.0040 & 0.307 & 1.028 \\
    track  & 1.83 & 0.518 & 0.738 & 0.0062 & 0.573 & 0.607 \\
    track2 & 1.73 & 0.402 & 0.683 & 0.0058 & 0.649 & 0.730 \\
    \bottomrule
    \end{tabular}
\end{table}
EMDB strongly reproduces the shared pedestrian-level error and temporal-cancellation behavior. 
Averaging approximately $(1.5-2.4)\times10^5$ mask samples reduces RMS bias by at most 18\%. For independent zero-mean errors, averaging this many samples would instead predict a reduction factor of only $1/\sqrt{N} \approx 0.002$.

The \textbf{Bonn} \cite{palazzolo2019iros} measurements are considerably weaker.
Their spatial ratios remain far above the independent-noise baseline, but the affine and temporal criteria are not consistently met and differencing amplifies the measured bias in two sequences.
Bonn uses sensor depth as the reference and optical flow for temporal correspondence, so sensor noise and correspondence error enter directly into the measured temporal residual. 
EMDB avoids both confounds through mesh ground truth and vertex correspondence. 
We therefore treat EMDB as the real-image validation of the synthetic findings. Bonn serves instead as a stress test in which sensor-depth noise and correspondence uncertainty are present, and the temporal diagnostic is correspondingly weaker.

\section{Error Transfer from the SLAM Map}\label{sec:scale_transfer}
The gauge of Section \ref{sec:reprojection_metric_gap} is selected by the depth prior, whose multiplicative component is invisible to the image measurement.
A common remedy is to align monocular depth to the metric static map already maintained by the visual-inertial backend.
Such a correction, however, does not introduce an additional metric observation independent of the static reconstruction: its reference is the reconstruction itself.
We therefore test directly whether metric error in that reference propagates to the corrected pedestrian depth.

\begin{table}[t]
\vspace{5pt}
\centering
\caption{\textbf{Controlled replacement of the static metric reference.} MAP uses SLAM-map depth, GT(-STATIC) uses ground-truth static depth with the same correction procedure. Median Signed Error (MedSE) and Median Absolute Error (MedAE) are pedestrian optical depth error in meters.}
\label{tab:transfer}
\setlength{\tabcolsep}{3pt}
\begin{tabular}{@{}lrrrrrrr@{}}
\toprule
& & & \multicolumn{2}{c}{MedSE} & \multicolumn{2}{c}{MedAE} \\ 
\cmidrule(lr){4-5}\cmidrule(lr){6-7}
Sequence & $N_{ped}$  & $median(\frac{ z_{map}}{z_{gt}})$ & MAP & GT & MAP & GT \\
\midrule
sub-24 & 25076 & 0.851 & -0.304 & 0.178 & 0.326 & 0.277 \\
sub-36 & 23433 & 0.831 & -0.576 & 0.151 & 0.583 & 0.323 \\
apt-01 & 19    & 0.915 & -3.581 & -3.553 & 3.581 & 3.553 \\
apt-02 & 489   & 0.945 & -0.829 & -0.734 & 0.830 & 0.746  \\
off-06 & 28732 & 0.894 & -0.544 & -0.041 & 0.550 & 0.215  \\
off-12 & 14943 & 0.913  & -0.378 & -0.128 & 0.441 & 0.259 \\
\bottomrule
\end{tabular}
\vspace{-20pt}
\end{table}

\subsection{Controlled Reference Replacement}\label{sec:scale_transfer_reference}
The production correction fits, once per processed keyframe, $a\frac{1}{z_{unc}} + b$ by RANSAC followed by weighted least squares over correspondences between the monocular depth map and static ORB-SLAM3 map points. 
Accepted parameters are exponentially smoothed and the resulting pair is applied uniformly to the keyframe depth map.

To isolate the contribution of the metric reference, we replay this correction under two conditions. 
\textbf{MAP} is the production procedure and uses the optical-axis depths of the static SLAM map points.
\textbf{GT-STATIC} is a GT-reference control that preserves the same correction model, RANSAC refinement procedure, parameter bounds, temporal smoothing, and static correspondence locations, but replaces each static map-point target depth by the simulator ground-truth depth at the corresponding pixel.
Pedestrian ground truth never enters either fit.

\subsection{The Static Reference is Metrically Biased}\label{sec:scale_transfer_metrically_biased}
At the static correspondences actually available to the correction, the reconstructed map is systematically compressed.
Across the six sequences, the median ratio $\frac{z_{map}}{z_{gt}}$ lies between 0.831 and 0.945. Thus the correction is fitted to a reference whose median depth is approximately 5.5\% to 16.9\% smaller than metric ground truth.
RANSAC limits the influence of individual outliers, but it cannot remove a systematic bias affecting the reference set as a whole.

\subsection{Reference Error Transfer to Pedestrian Depth }\label{sec:scale_transfer_error_transfer_pedestrian}
Table \ref{tab:transfer} compares the MAP correction with the GT-reference control. 
Because the two conditions use the same monocular prediction and correction procedure, their difference isolates the effect of the metric reference.
Replacing the static map depths with ground-truth static depth reduces the median absolute pedestrian depth error in every sequence. 
Excluding apt-01, for which only 19 valid pedestrian samples were available, the reduction ranges from 10.2\% to 60.9\%. 
The median signed bias also moves toward zero in every sequence, although the GT-referenced correction slightly overshoots zero on the two subway sequences.

The same relationship is visible across keyframes.
For the sequences with at least 20 evaluated keyframes,the Spearman correlation between static-reference error and the resulting change in pedestrian depth ranges from 0.57 to 0.97.

The GT-reference control does not remove all pedestrian error. 
A single global inverse-depth affine pair cannot represent spatially varying or non-affine prediction errors, and errors remain even when its static target is metrically correct.
These results show that map-based calibration does not provide an additional metric observation independent of the static reconstruction: systematic error in that reference propagates into the corrected pedestrian depth.




\section{Discussion}\label{sec:discussion}

\subsection{Implication for Dynamic-Object Frontends}\label{sec:discussion_implication}
The measured asymmetry is practical but is not an observability result. 
Absolute depth-lifted positions contain a substantial error component shared across points on the same pedestrian, so observing more points provides much less improvement than would be expected from independent errors.
Across both tested depth models, this shared component also persists between nearby observations, while the remaining point-specific error retains additional temporal dependence.
Consequently, short-term differencing can considerably cancel more error than spatial averaging.
The full 3D experiment confirms that this behavior is not limited to scalar optical depth but survives changing viewing rays and camera pose.

This suggests a representation choice for dynamic-object frontends. 
When a downstream task depends primarily on short-term motion, relative displacement can be substantially less sensitive to learned-depth bias than absolute depth-lifted position.
This does not make metric displacement observable from bearings alone: under the two-keyframe shared-translation model, its value still depends on the metric scale supplied by the depth prior.
The improvement is instead an empirical cancellation effect caused by the temporal persistence of the depth error.

The two tested depth networks differ in their absolute bias and affine-error parameters, but both exhibit the same estimator-relevant spatial and temporal structure.
The directly measured shared error and temporal dependence, rather than a particular affine error model, determine the different behavior of averaging and  differencing.

Where absolute metric position is required, calibrating monocular depth to the SLAM reconstruction does not supply an independent metric reference.
Section \ref{sec:scale_transfer} shows that systematic error in the static reconstruction propagates through this calibration into the corrected pedestrian depth.

\subsection{Scope}\label{sec:discussion_scope}
The primary measurements use synthetic imagery because it provides exact per-pixel depth and camera trajectories.
Real-image coverage is narrower: EMDB subjects lie at approximately 1.7-3.1 m and Bonn pedestrians at 1.2-2.3 m, whereas the synthetic data extend to approximately 7 m.
EMDB reproduces the poor spatial averaging and strong short-term temporal cancellation observed in the synthetic experiments. 
Bonn gives weaker temporal results when sensor-depth noise and optical-flow correspondence enter the evaluation.
We test two metric-depth networks, but the geometry and map-reference experiments use one ORB-SLAM3-based backend, so generality across visual-inertial backends is not experimentally established.

\subsection{Limitations}\label{sec:discussion_limitations}
The gauge result applies to the two-keyframe shared-translation model, which only approximates articulated pedestrian motion.
The scale collapse result of Sec. \ref{sec:reprojection_metric_gap_scale_collapse} specifically concerns the Euclidean consistency objective of Eq. \ref{eq:per_point_residual} under model mismatch, although other objectives may behave differently.
Longer windows, object size or motion priors, scene constraints, and additional sensing may provide further metric information.
The GT-STATIC experiment isolates the contribution of the static metric reference but is a diagnostic control rather than a deployable solution, and our temporal analysis is limited to 0.15-0.30 s intervals, over which the measured error persistence may be stronger than at longer horizons.
\section{Conclusion}\label{sec:conclusion}
Depth-lifted dynamic points can agree closely with the images while remaining metrically inaccurate.
Under the two-keyframe shared-translation model, the bearings admit a one-parameter family of metrically different exact solutions, so metric scale must come from information beyond the image measurements.
When the shared-translation model is not satisfied exactly, the Euclidean consistency objective instead favors contraction along this scale direction.

Across DA3 and Metric3D, up to 91\% of the depth-error MSE remaining after removal of the sequence-wide bias is shared across points on the same pedestrian, and this error persists across nearby observations.
The remaining point-specific error also exhibits temporal dependence, explaining why spatial averaging provides limited benefit while short-term differencing cancels error, including in full 3D displacement.
Finally, the GT-reference experiment shows that calibrating monocular depth against the static SLAM map transfers metric error from that reference into pedestrian depth.
Overall, reprojection consistency is insufficient to validate metric dynamic-object position, so accurate absolute localization depends on a metrically reliable constraint beyond the image measurement alone.


\addtolength{\textheight}{-12cm}   

\bibliographystyle{IEEEtran}
\bibliography{references}

\end{document}